\documentclass[runningheads]{llncs}
\usepackage{enumitem}
\usepackage{amsmath, amssymb, amsfonts, mathtools}
\usepackage{xcolor}
\usepackage{tabularray}
\usepackage{multirow}
\usepackage{multicol}
\usepackage{makecell}
\UseTblrLibrary{booktabs}     
\usepackage{graphicx}
\usepackage{hyperref}
\usepackage[misc]{ifsym}

\makeatletter
\newcommand{\printfnsymbol}[1]{%
  \textsuperscript{\@fnsymbol{#1}}%
}
\makeatother

\begin{document}
\title{TDSL: Text-Guided Dual-Stream Learning with CLIP for Generalized Multimodal Face Anti-Spoofing}
\titlerunning{TDSL: Text-Guided Dual-Stream Learning}
\author{Qingyong Chi\inst{1,2}\thanks{These authors contributed equally to this work.} \and
Hui Ma\inst{2}\printfnsymbol{1} \and
Yingjie Ma\inst{1,2}\and
Linlin Shen\inst{3,4(\text{\Letter})}\and
Zitong Yu\inst{2,4,5(\text{\Letter})}
}
\authorrunning{Q. Chi et al.}
\institute{College of Computer Science and Software Engineering, Shenzhen University\and
School of Computing and Information Technology, Great Bay University \and
Computer Vision Institute, School of Artificial Intelligence, Shenzhen University \and
Guangdong Provincial Key Laboratory of Intelligent Information Processing, Shenzhen University \and 
Shenzhen Key Laboratory of Media Security, Shenzhen University\\
\email{llshen@szu.edu.cn}\\
\email{zitong.yu@ieee.org}
}
\maketitle
\addtocounter{footnote}{-1} % 可选，用于保持脚注计数器正确

\begin{abstract}
Generalized multimodal face anti-spoofing (FAS), which integrate multiple visual modalities, aims to secure facial recognition systems against presentation attacks and ensure robust generalization across unseen deployment environments. Recent CLIP-based FAS methods have demonstrated notable effectiveness by leveraging the alignment between textual and visual representations. However, existing approaches predominantly focus on the class token while overlooking the patch tokens derived from Vision Transformer (ViT) blocks, which are essential for capturing subtle spoofing artifacts. To synergistically integrate the complementary strengths of the class token and the patch token, we propose Text-Guided Dual-Stream Learning (TDSL), a framework that fully harnesses the capacity of CLIP through two core components: Class Token Alignment (CTA) and Patch Attention Block (PAB). Specifically, CTA aligns the text token with the class token to extract global semantic features, while PAB enables the model to attend to fine-grained visual details. These two modules work in concert, allowing the model to jointly exploit high-level semantic context and localized spoofing cues for robust multimodal face anti-spoofing. Our experimental results on four benchmark datasets under different evaluation protocols demonstrate the effectiveness of the TDSL framework compared with existing state-of-the-art methods in terms of cross-domain generalization and multimodal detection accuracy. Code is available at https://github.com/SubstitutedYouth/TDSL.
\end{abstract}
\section{Introduction}

% 人脸识别系统易受呈现攻击威胁，推动人脸反欺骗成为关键防线。
Facial recognition (FR) systems are increasingly vulnerable to presentation attacks (PAs), where malicious actors utilize printed photographs, video replays, or 3D masks to bypass authentication, posing substantial risks across financial, transportation, and public safety sectors. Consequently, Face Anti-Spoofing (FAS) has emerged as a critical defense line.

% 早期手工特征方法表征不足，深度单模态方法在域内有效，但跨域泛化能力弱；域泛化技术如对抗训练、特征解耦等被引入以学习域不变特征，但在显著域偏移下仍不稳定。
Early handcrafted-feature approaches lack representational capacity. While data-driven unimodal (RGB-only) FAS methods \cite{george2019deep,nikisins2019domain} achieve promising intra-domain results, they suffer notable degradation under domain shifts. Domain generalization (DG) techniques such as adversarial training \cite{jia2020SSDG,jiang2023adversarial} and feature disentanglement \cite{liu2024cfpl,liu2022spoof,wang2022SSAN} have been employed to learn domain-invariant representations, yet remain unstable when facing large domain gaps.

% 多模态FAS融合RGB、深度、红外等信息，提供更丰富的欺骗线索，成为实际部署主流。但是，为单模态设计的DG方法直接迁移到多模态场景效果不佳。原因在于多模态性能和域泛化的原理不同：前者依赖跨模态对齐与协同交互，后者需要提取对环境和传感器差异鲁棒的域不变特征。
Multimodal FAS, integrating RGB, Depth, and Infrared (IR) modalities, exploits complementary physical cues such as spatial geometry and thermal emissivity, and has become a mainstream solution in practice. However, DG methods designed for unimodal inputs do not transfer well to multimodal scenarios. This is because multimodal performance and domain generalization rely on distinct principles: the former demands effective cross-modal alignment and synergistic interaction, while the latter requires isolating features invariant to environmental and sensor variations.

% 近期，基于CLIP等大规模视觉-语言模型的FAS方法展现了强大的泛化能力。然而，现有方法几乎只使用视觉Transformer (ViT) 的class token，忽略了patch token中丰富的细粒度空间信息，而这些低层次伪影（如摩尔纹、边缘模糊）对于呈现攻击检测至关重要。
Recently, CLIP-based FAS methods have demonstrated impressive generalization by aligning visual and textual representations. However, they overwhelmingly rely on the class token from the Vision Transformer (ViT), neglecting the rich fine-grained cues encoded in patch tokens. Such low-level artifacts (e.g., moiré patterns, edge blurring) are crucial for detecting subtle presentation attacks, thus limiting the discrimination capability of existing CLIP pipelines.

% 为此，我们提出文本引导的双流学习框架TDSL，充分释放CLIP潜力。它包含两个核心模块：Class Token Alignment (CTA) 将欺骗相关文本提示与视觉class token对齐，提取鲁棒的全局语义特征；Patch Attention Block (PAB) 以文本为锚点，利用注意力机制聚合patch token中的局部欺骗细节。两者协同，兼顾高级语义与细粒度信息。
To bridge this gap, we propose Text-Guided Dual-Stream Learning (TDSL), a framework that fully harnesses CLIP’s capacity through two synergistic components. Class Token Alignment (CTA) aligns textual embeddings of spoofing-related prompts with the visual class token to extract robust, modality-agnostic global semantics. Patch Attention Block (PAB) employs textual anchors and a dedicated attention mechanism to aggregate localized spoofing artifacts from patch tokens. By operating jointly, the model reasons over both high-level context and subtle visual minutiae.

%总之，我们的贡献可以归结如下：
%我们提出了一个基于CLIP的多模态FAS框架，名为Text-Guided Dual-Stream Learning (TDSL)，其具有良好的跨域泛化能力。
%为了充分利用CLIP的高级全局语义特征，我们提出了Class Token Alignment (CTA)，其将与欺骗相关提示的文本嵌入与视觉类别令牌进行对齐，从而使得模型具有可观的鲁棒性和跨模态泛化能力。
%为了充分利用CLIP的VIT层的patch embedding所包含的局部细粒度细节特征，我们提出了Patch Attention Block (PAB)，其将文本嵌入作为锚点，采用专用的注意力机制捕捉patch embedding中的欺骗细节并聚合多模态线索，从而使得模型具有可观的多模态细节捕捉能力。
%在四个多模态人脸活体检测（FAS）域泛化（DG）基准数据集（含四种评估协议）上开展的大量实验表明，TDSL方法达到了当前最优（SoTA）的跨域泛化性能。
In summary, the contributions of this work are summarized as follows:
\begin{itemize}[label=\textbullet]
\item We propose a CLIP-based multimodal Face Anti-Spoofing (FAS) framework, termed Text-Guided Dual-Stream Learning (TDSL), which exhibits robust cross-domain generalization capability.
\item To fully leverage the high-level global semantic features inherent in CLIP, we introduce Class Token Alignment (CTA). This mechanism explicitly aligns textual embeddings derived from spoofing-related prompts with the visual class token, thereby endowing the model with considerable robustness and enhanced cross-domain generalization capacity.
\item To effectively exploit the fine-grained local details encoded within the patch embeddings of CLIP's Vision Transformer (ViT) layers, we devise a Patch Attention Block (PAB). By employing textual embeddings as semantic anchors, PAB utilizes a dedicated attention mechanism to capture subtle spoofing artifacts distributed across patch embeddings and to aggregate multimodal cues, thereby equipping the model with a pronounced capability for multimodal detail perception.
\item Extensive experiments conducted on four multimodal FAS domain generalization (DG) benchmark datasets—encompassing four distinct evaluation protocols—demonstrate that the proposed TDSL framework achieves state-of-the-art (SOTA) cross-domain generalization performance.

\end{itemize}
\section{Related Works}

\textbf{Domain Generalized Unimodal Face Anti-Spoofing.}
%FAS 域泛化旨在多源域训练后在未见目标域中有效分辨攻击。早期策略包括对抗训练、元学习及风格-内容解耦以学习域不变特征。SA-FAS 保留域特定信息并通过 IRM 在分类层强制域不变性。测试时自适应与泛化方法无需微调即可适应目标域。数据层面，利用物理先验增强、扩散模型合成攻击样本或仅用真实样本学习可弥补数据稀缺。然而，这些单模态方案难以直接应对多模态中复杂的模态交互。
Domain generalization in FAS aims to learn from multiple source domains and generalize to unseen targets. Early strategies include adversarial training \cite{jiang2023adversarial,liu2022spoof,yue2023cyclically}, meta-learning \cite{cai2022learning,du2022energy}, and style-content disentanglement \cite{liu2024cfpl,wang2022SSAN,zhou2023IADG} to extract domain-invariant features. SA-FAS \cite{sun2023SA-FAS} retains domain-specific information while enforcing classifier-level invariance via IRM. Test-time adaptation \cite{li2025optimal} and generalization \cite{zhou2024test} methods enable dynamic adjustment to target domains without fine-tuning. Data-centric approaches augment training via physical priors \cite{cai2025towards}, diffusion-based attack synthesis (DiffFAS \cite{ge2024difffas}), or learning solely from bona fide samples (AG-FAS \cite{long2024generalized}). However, these unimodal designs do not adequately address the complex modality interactions in multimodal scenarios.

\textbf{Multimodal Face Anti-Spoofing.}
%多模态 FAS 融合 RGB、深度和红外等互补物理特征以提升检测能力。研究从通道拼接发展到多分支后期融合，近期引入注意力融合、自适应跨模态损失、跨模态变换以及动态特征增强融合方法（如 FusionMamba）。尽管域内表现优异，跨域泛化仍面临挑战：多模态可能加剧域偏移，方法在训练时重平衡模态判别力并在测试时抑制不可靠模态。模态缺失鲁棒性也日益受到关注。近期 PA-FAS 通过强化学习推理路径增强策略统一多模态融合、跨域泛化和可解释性。同时，多模态大语言模型催生了评估基准，如 SHIELD 评估其在 RGB、红外和深度模态上的欺骗与伪造检测推理能力。
Multimodal FAS exploits complementary cues from RGB, depth, and infrared sensors \cite{zhang2026multimodal}. Research has progressed from channel-wise concatenation \cite{george2020learning,nikisins2019domain} to multi-branch late fusion \cite{kong2024m,kong2022beyond,shen2019facebagnet,yu2020MM-CDCN}, and more recently to attention-based fusion \cite{deng2023attention}, adaptive cross-modal losses \cite{george2021CMFL}, and cross-modal transformations \cite{liu2021face}, as well as dynamic feature enhancement methods for multimodal fusion (e.g., FusionMamba \cite{xie2024fusionmamba}). Despite strong intra-domain performance, cross-domain generalization remains challenging: additional modalities can amplify domain shifts, motivating methods that rebalance modality contributions and suppress unreliable modalities at inference \cite{lin2025MMDG++,lin2024MMDG}, as well as studies on robustness to missing modalities \cite{liu2023ma,yu2024VP-FAS,yu2024AMA,yu2023flexible}. More recently, PA-FAS \cite{ma2026pa} introduces a reinforcement learning-based reasoning path augmentation strategy to unify multimodal fusion, cross-domain generalization, and interpretability. Concurrently, the emergence of multimodal large language models has spurred evaluation benchmarks for FAS, such as SHIELD \cite{Shi2025SHIELD}, which assesses detection reasoning across RGB, infrared, and depth modalities.

\textbf{CLIP-based Face Anti-Spoofing.}
%近期 FAS 研究转向利用 CLIP 等视觉-语言模型的强预训练先验，通过参数高效迁移学习克服小数据过拟合。FLIP 首次采用正负提示对微调 CLIP，后续工作通过提示学习捕捉视觉风格或域无关信息。CM-CLIP 将提示学习扩展到小样本跨模态泛化，利用 RGB 数据改进稀疏模态（深度、近红外）上的 FAS，引入细粒度提示模板与自适应差分卷积适配器。CLIP-SA 进一步利用文本密集空间的平滑性来引导视觉特征对齐以实现域泛化，引入细粒度提示模板和域感知适配器。此外，预测提示与数据无关的类增量学习方法也为提示式 FAS 持续适应新攻击类型提供了潜在策略。然而，现有方法几乎仅使用 ViT 类别标记，忽略了补丁标记中丰富的细粒度欺骗痕迹（如摩尔纹、边缘模糊）。这一局限激励本工作显式挖掘补丁级细节以增强泛化能力。
Recent FAS research has shifted to harnessing the priors of vision-language models such as CLIP, with parameter-efficient transfer learning addressing overfitting on small datasets. FLIP \cite{srivatsan2023FLIP} pioneered the use of positive/negative prompt pairs for fine-tuning, and subsequent works capture visual style (S-CPTL \cite{guo2024style}) or domain-agnostic information (FGPL \cite{hu2024fine}) through prompt learning. CM-CLIP \cite{ma2026cm} extends prompt learning to cross-modal few-shot generalization, utilizing RGB data to improve FAS on sparse modalities (Depth, NIR) via a fine-grained prompt template and an adaptive differential convolution adapter. CLIP-SA \cite{ma2026clip} further leverages the smoothness of the dense textual feature space to guide visual feature alignment for domain generalization, introducing fine-grained prompt templates and a domain-aware adapter. Predictive prompting frameworks (e.g., PrePrompt \cite{huang2026preprompt}) and data-free class-incremental learning methods (e.g., eTag \cite{huang2024etag}) have also been proposed, offering potential strategies for prompt-based FAS to handle evolving attack types without storing sensitive exemplars. However, existing methods overwhelmingly rely on the ViT class token, overlooking the rich fine-grained spoofing traces (e.g., moir\'e patterns, edge blurring) encoded in patch tokens. This limitation motivates our work, which explicitly exploits patch-level details to strengthen FAS generalization.
\section{Methods}

\begin{figure}
\includegraphics[width=\textwidth]{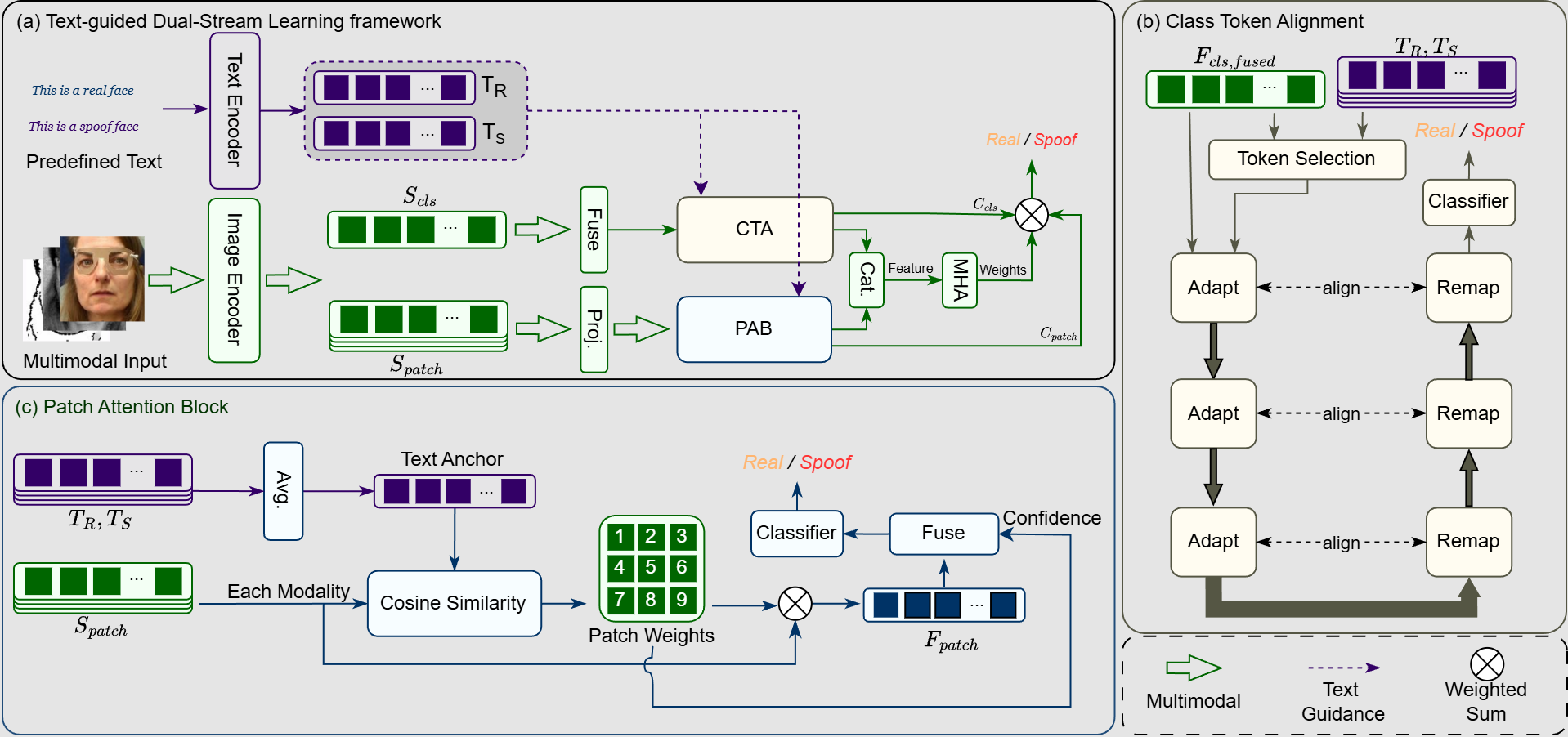}
\caption{Framework of the proposed TDSL. (a)Overall framework of Text-Guided Dual-Stream Learning (TDSL). (b) Details of the Class Token Alignment (CTA). (c)Details of the Patch Attention Block (PAB).} 
\label{fig:framework}
\end{figure}

\subsection{Overall Architecture}
%正如图\ref{fig:framework}(a)所示，受\cite{yu2025multi}启发，TDSL由双流骨干构成：类令牌流（CTA）和补丁令牌流（PAB）。两者均始于CLIP图像编码器，并以CLIP文本编码器输出的文本令牌为引导。文本编码器的输入为预定义的真假人脸描述。实验表明，同时微调图像和文本编码器（不冻结）性能最优。
As illustrated in Fig. \ref{fig:framework} (a), inspired by \cite{yu2025multi}, TDSL consists of a dual-stream backbone: a class token stream (CTA) and a patch token stream (PAB). Both streams originate from the CLIP image encoder and are guided by text tokens from the CLIP text encoder, which takes predefined textual descriptions of real and spoof faces as input. Fine-tuning both image and text encoders without freezing yields the best performance.

%\textbf{文本编码器}。预定义真/假人脸描述集$D_R=\{D_R^j\}_{j=1}^{N_R}$, $D_S=\{D_S^j\}_{j=1}^{N_S}$，由DeepSeek生成。经文本编码器得$T_R\in\mathbb{R}^{N_R\times\text{\textit{dim}}}$, $T_S\in\mathbb{R}^{N_S\times\text{\textit{dim}}}$，本文$\textit{dim}=512$。
\textbf{Text Encoder.} We predefine sets of real-face descriptions $D_R=\{D_R^j\}_{j=1}^{N_R}$ and spoof-face descriptions $D_S=\{D_S^j\}_{j=1}^{N_S}$, generated via DeepSeek. They are encoded by the CLIP text encoder into $T_R\in\mathbb{R}^{N_R\times\text{\textit{dim}}}$, $T_S\in\mathbb{R}^{N_S\times\text{\textit{dim}}}$, with $\textit{dim}=512$ in this work.

%\textbf{图片编码器}。输入批次图像$I\in\mathbb{R}^{B\times3\times H\times W}$，输出类令牌$S_{cls}\in\mathbb{R}^{B\times\text{\textit{dim}}}$和补丁令牌$S'_{patch}\in\mathbb{R}^{B\times C\times\text{\textit{dim'}}}$，其中$C=196$，$\textit{dim'}=768$。为文本引导，$S'_{patch}$经投影得$S_{patch}\in\mathbb{R}^{B\times C\times\text{\textit{dim}}}$。多模态时采用类似记号。
\textbf{Image Encoder.} Given a batch $I\in\mathbb{R}^{B\times3\times H\times W}$, the image encoder outputs the class token $S_{cls}\in\mathbb{R}^{B\times\text{\textit{dim}}}$ and patch tokens $S'_{patch}\in\mathbb{R}^{B\times C\times\text{\textit{dim'}}}$, where $C=196$ and $\textit{dim'}=768$ in this work. For text guidance, $S'_{patch}$ is projected to $S_{patch}\in\mathbb{R}^{B\times C\times\text{\textit{dim}}}$. Analogous notation is used for multiple modalities.

%\textbf{特征提取与分类}。双流特征$F_{cls}$和$F_{patch}$语义层级不同，故用独立分类器产生$C_{cls},C_{patch}\in\mathbb{R}^{B\times2}$。将$F_{cls}$与$F_{patch}$拼接，经多头自注意力和MLP得到聚合权重$weights\in\mathbb{R}^{B\times2}$，公式如下：
\textbf{Feature Extraction and Classification.} The two stream output features $F_{cls}$ and $F_{patch}$ encode different semantic levels, so independent classifiers are employed to produce $C_{cls},C_{patch}\in\mathbb{R}^{B\times2}$. To aggregate them, we concatenate $F_{cls}$ and $F_{patch}$, feed the result into a multi-head self-attention and an MLP to obtain a weight vector $weights\in\mathbb{R}^{B\times2}$, and combine predictions as follows:
\begin{equation}
    weights = softmax\bigg(MLP\big(MHA(cat(F_{cls}, F_{patch}))\big)\bigg),
\end{equation}
\begin{equation}
    C_{final} = weights[:, 0] \odot C_{cls} + weights[:, 1] \odot C_{patch},
\end{equation}
where $\text{cat}(\cdot, \cdot)$ denotes feature concatenation, $\text{MHA}(\cdot)$ is multi-head self-attention, $\text{MLP}(\cdot)$ is a multi-layer perceptron, $\text{softmax}(\cdot)$ normalizes weights over the two streams, and $\odot$ is element-wise multiplication.

\subsection{Class Token Alignment}
%由于类别令牌高度全局化且补丁令牌流已捕获细粒度多模态特征，各模态类别令牌信息有限，无需分别处理。因此先将三模态类别令牌拼接，经自注意力和投影得到融合令牌，详情略。
As class tokens encode highly globalized semantics and the patch stream captures fine-grained multimodal details, per-modality class tokens carry limited modality-specific information, making separate processing unnecessary. We thus first fuse them by concatenating the three modality class tokens followed by self-attention and a projection layer, as formulated in Eq.~\eqref{Fusion_eq}. For brevity, details are omitted.
\begin{equation}\label{Fusion_eq}
    F_{cls, fused} = proj\big(MHA(cat(S_{cls, RGB}, S_{cls, depth}, S_{cls, IR}))\big)
\end{equation}

%\textbf{U型文本-图像对齐模块 (U-TIA)}。微调预训练权重时加深适配模块虽可增强任务相关特征，但下游域泛化信息缺乏使深层结构易与特定攻击/环境产生虚假关联，降低跨域泛化性。约束输出至预训练空间可保留基础语义但限制伪造线索捕获，单纯加深又加剧过拟合。为此提出U-TIA，包含筛选与对齐：筛选以余弦相似度选出与图像令牌最相似的真/假文本令牌，降低复杂度；对齐的左半路径向下传递并收集中间表示用于对齐损失，右半路径对图像特征重映射并与浅层残差融合以调和深度-泛化矛盾，文本特征直接复制左半输出。对齐模块每层进行语义对齐损失，并将深层视觉嵌入$v_{i+1}$重映射回浅层空间与$v_i$残差得到$v'_i$以增强泛化特征。第$i$层公式如下：
\textbf{U-shaped Text-Image Alignment Module (U-TIA).} Deepening adaptation modules when fine-tuning can enhance task-specific features, but the scarcity of domain-generalizable information in downstream data makes deeper layers prone to capturing spurious correlations tied to specific attacks or environments, hurting cross-domain performance. Constraining outputs to the pretrained space preserves basic semantics but limits forgery cue extraction, while naive deepening worsens overfitting. We introduce U-TIA with two stages: \textit{selection} and \textit{alignment}. Selection picks the real and spoof text tokens most similar (cosine) to the image token to reduce complexity. In the alignment U-structure, the left half propagates selected tokens downward, collecting intermediate representations for the alignment loss; the right half remaps image features back to shallower spaces and fuses them via residuals to reconcile depth and generalization, while text features are simply copied from the left. At each layer, semantic alignment is enforced by a loss, and the deeper visual embedding $v_{i+1}$ is remapped and residually combined with $v_i$ to obtain $v'_i$, strengthening generalization. For layer $i$:
\begin{equation}
    v'_i = \overbrace{Adapt(v_{i-1})}^{\text{Equal to}~v_i} + Remap(v_{i+1}),
\end{equation}
\begin{equation}
    t_i = Adapt(t_{i-1}), \quad t'_i = t_i,
\end{equation}
where $Adapt$ and $Remap$ are modified multi-head self-attention modules with learnable head-wise scaling and an MLP. $v_0$ is the fused multimodal class token, $t_0$ the selected text guidance token (real/spoof; symmetric notation used for brevity).

%\textbf{对齐损失}。为将融合的图像令牌对齐到文本语义空间，定义损失度量图像与文本令牌的距离：
\textbf{Alignment Loss.} To align the fused image tokens with the text semantic space, we define a loss measuring the distance between visual and textual representations:
\begin{equation}
    L_{align} = \sum_{i=0}^{2n+1} CE\big([\cos(V_i, T_{spoof, i}), \cos(V_i, T_{real, i})], smoothed\_label\big),
\end{equation}
where $n$ is the one-sided depth of the U-structure, and the $2n+1$ pairs come from the left/right outputs plus initial $v_0,t_0$.

%将余弦相似度拼接作为预分类结果并用真实标签监督，可促使每层图像特征相应靠近或远离文本令牌。最终U-TIA输出$v'_0$直接送入分类器。同时，由于CTA以文本为语义锚点，分类器必须适应文本语义空间，因此也需将文本令牌$T_R,T_S$输入分类器并用真实/欺骗标签进行训练；对图像令牌的分类结果同样施加监督。对应的损失函数分别定义如下：
Concatenating cosine similarities and applying cross-entropy encourages hierarchical alignment with ground-truth labels. The final U-TIA output $v'_0$ is passed to the classifier. Furthermore, because the CTA stream relies on text as a semantic anchor, the classifier must also be adapted to the text space. Hence, text tokens $T_R,T_S$ are fed into the classifier and trained with corresponding labels; the classification result of image tokens is supervised as well. The respective losses are defined as:
\begin{equation}
    L_{cls}^{text} = CE(Classifier(T_S), label_{real}) + CE(Classifier(T_R), label_{spoof}),
\end{equation}
\begin{equation}
    L_{cls}^{img} = CE(Classifier(v'_0), smoothed\_label).
\end{equation}
%CTA总损失为上述三项之和：
The overall CTA loss is the sum of the three terms:
\begin{equation}
    L_{CTA} = L_{align} + L_{cls}^{text} + L_{cls}^{img}.
\end{equation}

\subsection{Patch Attention Block}
%补丁级特征为FAS提供细粒度线索。现有工作多聚焦于类别令牌或仅将补丁令牌作为辅助。CFPL~\cite{liu2024cfpl} 和S‑CPTL~\cite{guo2024style} 初步验证了利用补丁令牌捕捉伪造细节或提取风格的可能性。基于此，我们设计了由文本令牌引导的补丁注意力模块。
Patch-level features supply diverse fine-grained cues for FAS. While most works focus on the class token or partially use patch tokens as auxiliary, CFPL~\cite{liu2024cfpl} and S‑CPTL~\cite{guo2024style} have demonstrated the viability of capturing forgery traces or style from patch tokens. Building on these, we design a text-guided patch attention module.

%如图\ref{fig:framework}(c)所示，PAB的输入为投影后的补丁令牌$S_{patch} \in \mathbb{R}^{B \times C \times \text{\textit{dim}}}$。为捕捉与文本语义相近的补丁，我们先对真实文本令牌平均得到锚点$A_R$，计算每个补丁与$A_R$的余弦相似度作为权重，加权聚合得到与真实描述相关的特征$F_{patch,real}$。虚假文本锚点的计算完全类似，得到$F_{patch,spoof}$。
As shown in Fig.~\ref{fig:framework}(c), PAB takes the projected patch tokens $S_{patch} \in \mathbb{R}^{B \times C \times \text{\textit{dim}}}$ as input. To capture patches semantically close to the text guidance, we average the real text tokens to obtain an anchor $A_R$, compute cosine similarities between each patch and $A_R$, and use them as weights to aggregate patches into a real-description-related feature $F_{patch,real}$. The spoof anchor is computed analogously, yielding $F_{patch,spoof}$.
\begin{equation}
    w_R = \cos(S_{patch}, A_R) \in \mathbb{R}^{B \times C}
\end{equation}
\begin{equation}
    F_{patch,real} = \sum_{i=0}^C w_R[:,i] \odot S_{patch}[:,i,:] \in \mathbb{R}^{B \times \textit{dim}}
\end{equation}

%训练时，根据标签选择$F_{patch,real}$或$F_{patch,spoof}$作为输出。推理时无标签，我们利用补丁与文本的整体相关性来融合两者：将权重沿补丁维度求和得到$sim_{real}$和$sim_{spoof}$，再以其归一化值作为系数融合特征对。
During training, the output is selected from $F_{patch,real}$ or $F_{patch,spoof}$ based on the label. At inference, we sum the patch weights to obtain global relevance scores $sim_{real}, sim_{spoof}$, and fuse the two features with normalized scores:
\begin{equation}
\label{fuse_patch}
    F_{patch} = \lambda_{real} \cdot F_{patch,real} + \lambda_{spoof} \cdot F_{patch,spoof},
\end{equation}
where $\lambda_t = \frac{sim_t}{sim_{real}+sim_{spoof}},\quad t \in \{\text{real}, \text{spoof}\}$.

%上述过程对每个模态独立执行。为聚合多模态，我们以相关性分数之差作为各模态的置信度$confidence = |sim_{real}-sim_{spoof}|$，将其作为权重，按式 \eqref{fuse_patch} 方式融合各模态特征，得到PAB最终输出。PAB损失由该特征经分类器与真实标签的交叉熵给出。
The above procedure is performed per modality. To aggregate across modalities, we use the score difference $confidence = \lvert sim_{real}-sim_{spoof}\rvert$ as the modality weight, and fuse features from all modalities in the same manner as Eq.~\eqref{fuse_patch}. The PAB loss is the cross-entropy between the final fused prediction and the ground truth.
\section{Experiments}

\subsection{Experimental Setup}
%我们的训练和测试协议的数据均为RGB、depth、infrared（IR），且输入数据将会被resize为224\times 224 \times 3。后续有关缺失模态衡量（missing-modality simulation）测试通过将对应模态置零实现。Backbone的CLIP将以ViT-B/16预训练权重初始化，并且并不冻结参数。训练期间，采用AdamW优化器训练，学习率为 $5\time 10^{-6}$，权重衰减系数为$1\time 10^{-3}$，批次大小为24。模型共经过300轮训练轮次。为保证训练的稳定和收敛，我们将mHC\cite{xie2025mhc}应用于CTA的U-TIA模块，且该mHC以mHC-lite\cite{yang2026mhc}实现。
The data employed for both training and testing protocols comprise RGB, depth, and infrared (IR) modalities, and all input samples are resized to a resolution of $224 \times 224 \times 3$. Missing modality simulation during evaluation is conducted by setting the corresponding modality to zero. The CLIP backbone is initialized with the ViT-B/16 pretrained weights, and no parameters are frozen during training. The depth of the layers in the CTA is set to 7. The model is optimized using the AdamW optimizer with a learning rate of $5 \times 10^{-6}$ and a weight decay coefficient of $1 \times 10^{-3}$. The batch size is set to 24, and training proceeds for a total of 300 epochs. 

%为了充分评估（comprehensive evaluations），我们将跟随由\cite{lin2024MMDG, lin2025MMDG++, yang2025DADM}大规模benchmark，其中包含四个prominent多模态FAS数据集，i.e.，CASIA-CeFA(C) \cite{liu2021casia}, PADISI-Face (P) \cite{rostami2021detection}, CASIA-SURF (S) \cite{zhang2020casia}, and WMCA(W)\cite{george2019biometric}，且定义了跨域评估协议。半总错误率（HTER）与曲线下面积（AUC）被用作评估指标。
\textbf{Multi-Modal Cross-Domain Benchmark.} To make comprehensive evaluations, we follow the large-scale benchmark adopted in \cite{lin2025MMDG++,lin2024MMDG,yang2025DADM}, which involves four prominent multimodal FAS datasets, namely CASIA‑CeFA (C) \cite{liu2021casia}, PADISI‑Face (P) \cite{rostami2021detection}, CASIA‑SURF (S) \cite{zhang2020casia}, and WMCA (W) \cite{george2019biometric}, and defines cross-domain evaluation protocols. The Half Total Error Rate (HTER) and the Area Under the Curve (AUC) are adopted as the evaluation metrics. For more protocol details, please refer to the supplementary material.

\begin{table}[t!]
% \centering
\caption{Cross-dataset testing results (\%) under the complete-modal scenarios (\textbf{Protocol 1}) among CASIA-CeFA(C), PADISI(P), CASIA-SURF(S), and WMCA(W).The best results are in \textbf{bold}.}
\label{table:protocol1}
\resizebox{\textwidth}{!}{
\centering
\begin{tabular}{lcccccccccc}

\Xhline{1.2pt}
\multirow{2}{*}{\textbf{Method}} 
& \multicolumn{2}{c}{\textbf{CPS $\rightarrow$ W}}
& \multicolumn{2}{c}{\textbf{CPW $\rightarrow$ S}}
& \multicolumn{2}{c}{\textbf{CSW $\rightarrow$ P}}
& \multicolumn{2}{c}{\textbf{PSW $\rightarrow$ C}}
& \multicolumn{2}{c}{\textbf{Average}} \\
\cline{2-11}
& HTER$\downarrow$ & AUC$\uparrow$
& HTER$\downarrow$ & AUC$\uparrow$
& HTER$\downarrow$ & AUC$\uparrow$
& HTER$\downarrow$ & AUC$\uparrow$
& HTER$\downarrow$ & AUC$\uparrow$ \\
\Xhline{1.2pt}

% ===================== 上半部分方法 =====================
SSDG\cite{jia2020SSDG} & 26.09 & 82.03 & 28.50 & 75.91 & 41.82 & 60.56 & 40.48 & 62.31 & 34.22 & 70.20 \\
SSAN\cite{wang2022SSAN} & 17.73 & 91.69 & 27.94 & 79.04 & 34.49 & 68.85 & 36.43 & 69.29 & 29.15 & 77.22 \\
IADG\cite{zhou2023IADG} & 27.02 & 86.50 & 23.04 & 83.11 & 32.06 & 73.83 & 39.24 & 63.68 & 30.34 & 76.78 \\
SA-FAS\cite{sun2023SA-FAS} & 23.04 & 83.11 & 32.06 & 73.83 & 39.24 & 63.68 & 30.34 & 76.78 & 31.17 & 74.28 \\
ViTAF\cite{huang2022ViTAF} & 20.58 & 85.82 & 29.16 & 77.80 & 30.75 & 73.03 & 39.75 & 63.44 & 30.06 & 75.02 \\
MM-CDCN\cite{yu2020MM-CDCN} & 38.92 & 65.39 & 42.93 & 59.79 & 41.38 & 61.51 & 48.14 & 53.71 & 42.84 & 60.10 \\
CMFL\cite{george2021CMFL} & 18.22 & 88.82 & 31.20 & 75.66 & 26.68 & 80.85 & 36.93 & 66.82 & 28.26 & 78.04 \\
AMA\cite{yu2024AMA} & 17.56 & 88.74 & 27.50 & 80.00 & 21.18 & 85.51 & 47.48 & 55.56 & 28.43 & 77.45 \\
VP-FAS\cite{yu2024VP-FAS} & 16.26 & 91.22 & 24.42 & 81.07 & 21.76 & 85.46 & 39.35 & 66.55 & 25.45 & 81.08 \\
FLIP\cite{srivatsan2023FLIP} & 13.19 & 93.79 & 11.73 & 94.93 & 17.39 & 90.63 & 22.14 & 83.95 & 16.11 & 90.83 \\
% ===================== 下半部分方法 =====================
MMDG\cite{lin2024MMDG} & 12.79 & 93.83 & 15.32 & 92.86 & 18.95 & 88.64 & 29.93 & 76.52 & 19.25 & 87.96 \\
DADM\cite{yang2025DADM} & 11.71 & 94.89 & \textbf{6.92} & \textbf{97.66} & 19.03 & 88.22 & 16.87 & 91.08 & 13.63 & 92.96 \\
MMDG++\cite{lin2025MMDG++} & \textbf{2.08} & \textbf{99.82} & 8.72 & 96.77 & 10.24 & 94.97 & 18.87 & 89.28 & 9.98 & 95.21 \\
\hline
TDSL(ours) & 5.51 & 99.06 & 9.12 & 96.09 & \textbf{4.34} & \textbf{98.38} & \textbf{8.51} & \textbf{96.84} & \textbf{6.87} & \textbf{97.59} \\
\Xhline{1.2pt}
\end{tabular}
}
\end{table}

\subsection{Cross-Domain Testing}
We compare our approach with three categories of models:
\begin{itemize}
    \item [(1)] \textbf{Unimodal DG methods:} SSDG \cite{jia2020SSDG}, SSAN \cite{wang2022SSAN}, IADG \cite{zhou2023IADG}, SA-FAS \cite{sun2023SA-FAS}, ViTAF \cite{huang2022ViTAF}, and FLIP \cite{srivatsan2023FLIP};
    \item [(2)] \textbf{Multimodal non-DG methods:} MM-CDCN \cite{yu2020MM-CDCN}, CMFL \cite{george2021CMFL}, AMA \cite{yu2024AMA}, and VP-FAS \cite{yu2024VP-FAS};
    \item [(3)] \textbf{Multimodal DG methods:} MMDG \cite{lin2024MMDG}, DADM \cite{yang2025DADM}, and MMDG++ \cite{lin2025MMDG++}.
\end{itemize}
For approaches that were not originally devised for multimodal FAS, to make them compatible with multi-modal protocols, we concatenate all three modalities along the channel dimension and introduce a trainable convolution layer to adapt to a 3-channel input.

\textbf{Results on Protocol 1: Complete Modalities.}
Under the complete‑modal cross‑dataset setting of Protocol 1, our TDSL framework achieves an average HTER of 6.87\% and AUC of 97.59\%, establishing a new state‑of‑the‑art and substantially surpassing all unimodal, traditional multimodal, and advanced domain‑generalization baselines (Table~\ref{table:protocol1}). In contrast, unimodal DG methods such as SSDG and SSAN suffer from average HTERs exceeding 29\%, and traditional multimodal approaches (e.g., AMA, CMFL, VP‑FAS) remain above 25\% HTER, indicating limited cross‑domain robustness. Even the CLIP‑based unimodal method FLIP yields a much higher average HTER of 16.11\%, highlighting that multimodal integration guided by text semantics is critical. Compared with the leading multimodal DG method MMDG++ (HTER 9.98\%, AUC 95.21\%), TDSL reduces the average HTER by 3.11 percentage points and raises AUC by 2.38 percentage points. Notably, TDSL attains the lowest HTER on two sub‑protocols (4.34\% on CSW→P and 8.51\% on PSW→C), and remains highly competitive on the other two (5.51\% on CPS→W and 9.12\% on CPW→S). These results confirm that the text‑guided dual‑stream design effectively captures domain‑invariant global semantics and fine‑grained artifacts, enabling robust cross‑dataset generalization across all evaluated domain shifts.

\begin{table}[t!]

\caption{Cross-dataset testing results (\%) under the scenarios with missing modalities at inference stage (\textbf{Protocol 2}) among CASIA-CeFA(C), PADISI(P), CASIA-SURF(S), and WMCA(W).The best results are in \textbf{bold}. \textbf{D} and \textbf{IR} refer to depth and infrared modality respectively.}
\label{table:protocol2}
\resizebox{\textwidth}{!}{
\centering
\begin{tabular}{lcccccccc}

\Xhline{1.2pt}
\multirow{2}{*}{\textbf{Method}} 
& \multicolumn{2}{c}{\textbf{Missing IR}}
& \multicolumn{2}{c}{\textbf{Missing D}}
& \multicolumn{2}{c}{\textbf{Missing D \& IR}}
& \multicolumn{2}{c}{\textbf{Average}} \\
\cline{2-9}
& HTER$\downarrow$ & AUC$\uparrow$
& HTER$\downarrow$ & AUC$\uparrow$
& HTER$\downarrow$ & AUC$\uparrow$
& HTER$\downarrow$ & AUC$\uparrow$ \\
\Xhline{1.2pt}

% ===================== 上半部分方法 =====================
SSDG\cite{jia2020SSDG} & 37.64 & 66.57 & 38.92 & 65.45 & 39.18 & 65.22 & 38.58 & 65.75 \\
SSAN\cite{wang2022SSAN} & 41.20 & 61.92 & 36.77 & 69.21 & 33.52 & 73.38 & 37.16 & 68.17 \\
IADG\cite{zhou2023IADG} & 42.17 & 61.83 & 40.72 & 58.72 & 37.50 & 66.90 & 40.13 & 62.49 \\
SA-FAS\cite{sun2023SA-FAS} & 39.80 & 62.69 & 36.30 & 69.07 & 33.08 & 74.29 & 36.40 & 68.68 \\
ViTAF\cite{huang2022ViTAF} & 35.88 & 69.40 & 34.99 & 73.22 & 35.89 & 69.61 & 35.59 & 70.64 \\
MM-CDCN\cite{yu2020MM-CDCN} & 43.60 & 58.38 & 44.90 & 55.35 & 44.54 & 55.08 & 44.35 & 56.27 \\
CMFL\cite{george2021CMFL} & 30.55 & 75.42 & 31.37 & 74.62 & 31.89 & 74.29 & 31.27 & 74.78 \\
AMA\cite{yu2024AMA} & 32.30 & 74.06 & 29.25 & 77.70 & 31.48 & 75.82 & 31.01 & 75.86 \\
VP-FAS\cite{yu2024VP-FAS} & 29.63 & 77.51 & 29.13 & 78.27 & 30.47 & 76.31 & 29.74 & 77.36 \\
FLIP\cite{srivatsan2023FLIP} & 24.06 & 84.04 & 23.66 & 83.90 & 27.07 & 79.79 & 27.93 & 79.44 \\
% ===================== 下半部分方法 =====================
MMDG\cite{lin2024MMDG} & 23.39 & 83.82 & 24.89 & 82.39 & 25.26 & 81.86 & 24.51 & 82.69 \\
DADM\cite{yang2025DADM} & 20.82 & 85.28 & 21.56 & 85.17 & 22.61 & 84.04 & 21.66 & 84.83 \\
MMDG++\cite{lin2025MMDG++} & 15.56 & 91.05 & \textbf{15.11} & \textbf{92.01} & 17.64 & 89.51 & 16.10 & 90.85 \\
\hline
TDSL(ours) & \textbf{7.67} & \textbf{96.98} & 16.27 & 91.32 & \textbf{16.56} & \textbf{90.66} & \textbf{13.50} & \textbf{92.99}\\
\Xhline{1.2pt}
\end{tabular}
}
\vspace{-20pt}
\end{table}

\textbf{Results on Protocol 2: Test-Time Modality Missing.}
Under Protocol 2, where certain modalities are missing at test time, TDSL achieves a new state‑of‑the‑art average HTER of 13.50\% and AUC of 92.99\%, notably surpassing the previous best method MMDG++ (16.10\% HTER, 90.85\% AUC) (Table~\ref{table:protocol2}). In the most favorable scenario where infrared is missing, TDSL obtains an HTER of merely 7.67\% and an AUC of 96.98\%, approaching its full‑modality performance, while all competing methods suffer substantially higher errors. When depth is missing, TDSL records a competitive HTER of 16.27\% and AUC of 91.32\%, still outperforming DADM (21.56\% HTER) and MMDG (24.89\% HTER). Even in the strict RGB‑only setting (both depth and infrared missing), TDSL maintains robust accuracy with an HTER of 16.56\% and AUC of 90.66\%, far below the error rates of unimodal FLIP (27.07\% HTER) and conventional multimodal baselines (mostly more than 30\% HTER). These results confirm that the proposed text‑guided dual‑stream architecture not only excels with full modalities but also degrades gracefully under sensor‑dropout, offering resilient generalization for realistic deployment scenarios.

\begin{table}[t!]
\centering
\begin{minipage}[t]{0.52\textwidth}
    \centering
    \resizebox{\textwidth}{!}{%
        \begin{minipage}{\textwidth}
            \caption{Cross-dataset testing results (\%) under the limited source domain scenarios (\textbf{Protocol 3}) among CASIA-CeFA(C), PADISI(P), CASIA-SURF(S), and WMCA(W). The best results are in \textbf{bold}.}
            \label{table:protocol3}
            \begin{tabular}{lcccc}
                \Xhline{1.2pt}
                \multirow{2}{*}{\textbf{Method}} 
                & \multicolumn{2}{c}{\textbf{PS $\rightarrow$ CW}}
                & \multicolumn{2}{c}{\textbf{CW $\rightarrow$ PS}} \\
                \cline{2-5}
                & HTER$\downarrow$ & AUC$\uparrow$
                & HTER$\downarrow$ & AUC$\uparrow$ \\
                \Xhline{1.2pt}
                SSDG\cite{jia2020SSDG} & 46.98 & 54.29 & 25.34 & 80.17 \\
                SSAN\cite{wang2022SSAN} & 39.10 & 67.19 & 26.55 & 80.06 \\
                IADG\cite{zhou2023IADG} & 39.70 & 63.46 & 22.82 & 83.85 \\
                SA-FAS\cite{sun2023SA-FAS} & 36.59 & 70.03 & 25.20 & 81.06 \\
                ViTAF\cite{huang2022ViTAF} & 39.93 & 61.31 & 29.64 & 77.36 \\
                MM-CDCN\cite{yu2020MM-CDCN} & 47.00 & 51.94 & 29.28 & 76.88 \\
                CMFL\cite{george2021CMFL} & 39.43 & 63.17 & 31.86 & 72.75 \\
                AMA\cite{yu2024AMA} & 38.06 & 67.64 & 29.25 & 76.89 \\
                VP-FAS\cite{yu2024VP-FAS} & 44.37 & 60.83 & 25.90 & 81.79 \\
                FLIP\cite{srivatsan2023FLIP} & 23.85 & 83.46 & 15.92 & 92.38 \\
                MMDG\cite{lin2024MMDG} & 36.60 & 70.35 & 20.12 & 88.24 \\
                DADM\cite{yang2025DADM} & 20.40 & 89.51 & 12.61 & 93.81 \\
                MMDG++\cite{lin2025MMDG++} & 21.55 & 86.73 & \textbf{10.67} & \textbf{95.95} \\
                \hline
                TDSL(ours) & \textbf{11.86} & \textbf{93.13} & 14.19 & 91.34 \\
                \Xhline{1.2pt}
            \end{tabular}
        \end{minipage}
    }
\end{minipage}
\hfill
\begin{minipage}[t!]{0.45\textwidth}
    \centering
    \begin{minipage}{\linewidth}
        \caption{Ablation results on the proposed Dual-Stream Architecture. The best results are in \textbf{bold}.}
        \label{table:ablation1}
        \resizebox{\linewidth}{!}{%
            \begin{tabular}{ccccc}
                \Xhline{1.2pt}
                \textbf{Backbone}
                & \textbf{CTA}
                & \textbf{PAB}
                & HTER$\downarrow$ & AUC$\uparrow$ \\
                \Xhline{1.2pt}
                \checkmark & - & - & 29.99 & 79.21 \\
                \checkmark & \checkmark & - & 14.94 & 92.87 \\
                \checkmark & \checkmark & \checkmark & \textbf{11.86} & \textbf{93.13} \\
                \Xhline{1.2pt}
            \end{tabular}
        }
    \end{minipage}
    
    \vspace{35px}  % 两个小表格之间的垂直间距
    
    \begin{minipage}{\textwidth}
        \setlength{\tabcolsep}{9pt}
        \caption{Ablation results on the depth of U-TIA in the CTA. The best results are in \textbf{bold}.}
        \label{table:ablation2}
        \resizebox{\textwidth}{!}{%
            \begin{tabular}{ccc}
                \Xhline{1.2pt}
                \textbf{Depth}
                & HTER$\downarrow$ & AUC$\uparrow$ \\
                \Xhline{1.2pt}
                1 & 15.27 & 92.00 \\
                3 & 25.38 & 82.63 \\
                5 & 12.28 & 92.51 \\
                7 & \textbf{11.86} & \textbf{93.13} \\
                9 & 20.48 & 86.09 \\
                \Xhline{1.2pt}
            \end{tabular}
        }
    \end{minipage}%
\end{minipage}
\vspace{-20pt}
\end{table}

\textbf{Results on Protocol 3: Limited Source Domains.}
Under the limited source evaluation defined by Protocol 3, as shown in Table \ref{table:protocol3}, despite the constrained source data, TDSL demonstrates strong and robust performance. In the highly difficult PS → CW transfer, which involves a pronounced domain shift, TDSL achieves an HTER of only 11.86\% and an AUC of 93.13\%, establishing a new state-of-the-art result on this sub-protocol. This represents a substantial improvement over the next best methods, DADM (20.40\% HTER) and MMDG++ (21.55\% HTER), with an absolute HTER reduction of 8.54 and 9.69 percentage points, respectively, while elevating the AUC by 3.62 percentage points over DADM’s 89.51\%. For the CW → PS direction, TDSL attains an HTER of 14.19\% and an AUC of 91.34\%. Although MMDG++ records a lower HTER of 10.67\% on this split, TDSL still outperforms DADM (12.61\% HTER) and all other baselines by a clear margin, confirming its competitive capacity. Notably, while most unimodal and conventional multimodal methods suffer from severe degradation—often exceeding 35–40\% HTER on PS → CW—TDSL maintains consistent reliability. These results highlight that the text-guided dual-stream architecture of TDSL, which jointly leverages global semantic alignment and fine-grained patch attention, enables effective extraction of generalizable spoofing cues even when trained on limited source domains, thereby ensuring robust performance across both evaluation directions.

\begin{figure}[t!]
\includegraphics[width=\textwidth]{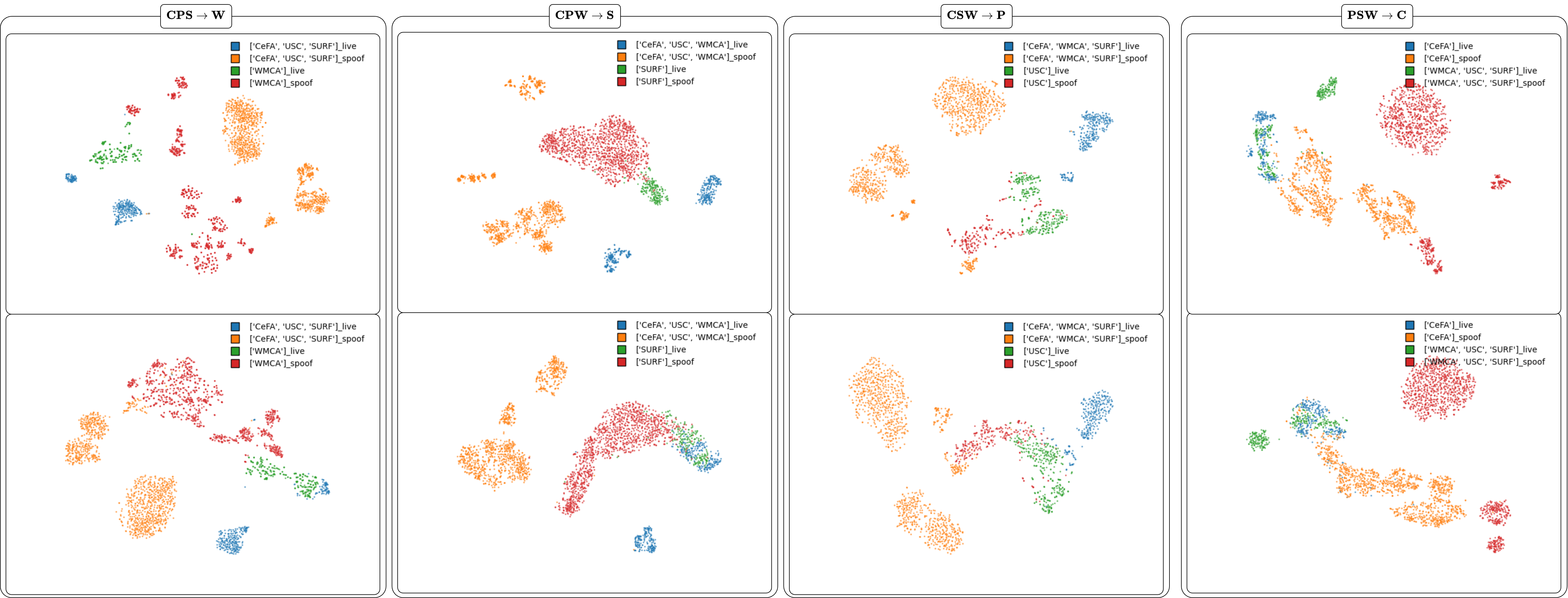}
\caption{t‑SNE visualization of the features learned by TDSL. The upper half corresponds to features extracted from the CTA stream (class token), while the lower half corresponds to features aggregated from PAB stream (patch tokens). } 
\label{fig:visualize}
\vspace{-15pt}
\end{figure}

\subsection{Ablation Study}
\textbf{Experimental Setup}. All ablation studies in this section are conducted under the PS $\rightarrow$ CW sub‑protocol of Protocol 3 with HTER and AUC as evaluation metrics. 

\textbf{Effectiveness of Dual-Stream Architecture.}
Table~\ref{table:ablation1} reports the coarse-grained ablation results under Protocol~3, which progressively integrates the proposed CTA and PAB modules onto the CLIP backbone. Using only the backbone yields a high HTER of 29.99\% and a low AUC of 79.21\%, indicating that the raw pretrained features alone are insufficient for cross-domain generalization. Adding the CTA module substantially improves performance, reducing HTER to 14.94\% and boosting AUC to 92.87\%, which validates that aligning visual class tokens with textual semantics effectively captures domain-invariant global features. Further incorporating the PAB module achieves the best performance, with HTER dropping to 11.86\% and AUC rising to 93.13\%. This demonstrates that the patch-level attention mechanism successfully extracts fine-grained spoofing cues that complement the global semantics, and the two streams work synergistically to enhance multimodal generalization.

\textbf{Effectiveness of U-TIA Depth.}
Table~\ref{table:ablation2} investigates the impact of the number of layers in the U‑TIA module on Protocol~3. When the depth is set to 1, the model already achieves a competitive HTER of 15.27\% and AUC of 92.00\%, showing that even a shallow alignment structure is beneficial. Increasing the depth to 5 layers further improves HTER to 12.28\% and AUC to 92.51\%, and the optimal performance is reached at 7 layers with an HTER of 11.86\% and AUC of 93.13\%. However, excessively deepening the module to 9 layers leads to a clear degradation (HTER 20.48\%, AUC 86.09\%), indicating that too many transformation layers introduce overfitting to source-domain-specific patterns and undermine generalization. These results confirm that a moderate depth (7 layers) best balances semantic alignment and the preservation of domain-invariant representations.

\subsection{Visualization and Analysis}
The t-SNE visualization in Fig.~\ref{fig:visualize} clearly illustrates the distinct characteristics of the features produced by the two streams of our TDSL framework under the complete-modal Protocol 1 setting. The representations extracted by the CTA stream (upper row) exhibit well-separated and compact clusters for real and spoof samples, indicating that the text-guided global semantic alignment effectively learns domain-invariant and highly discriminative features. This observation aligns with the strong cross-domain generalization performance achieved by CTA alone. In contrast, the features from the PAB stream (lower row), while still demonstrating meaningful separation, display a more scattered distribution with a certain degree of overlap between the two classes. This suggests that although the patch-level attention mechanism successfully captures fine-grained spoofing artifacts, its feature representations are comparatively more vulnerable to domain shifts and noise, leaving room for further improvement. 
\section{Conclusion}
%在本论文中，我们提出了文本引导双流学习（TDSL）框架，通过在CLIP范式下联合类别令牌对齐与补丁令牌注意力机制，有效应对了多模态人脸反欺骗的泛化挑战。在四个基准数据集与多种评估协议上的大量实验表明，TDSL实现了当前最优的跨域泛化性能，显著超越单模态与多模态基线方法。核心组件包括配备U型文本-图像对齐（U-TIA）模块的类别令牌对齐（CTA）流，调和了适配深度与泛化保留的矛盾，以及补丁注意力模块（PAB），在文本语义引导下精准捕获细粒度欺骗痕迹。尽管取得上述进展，本工作仍存在若干局限：框架依赖人工预定义的文本描述，其质量与覆盖范围可能限制语义对齐的上限；PAB在推理阶段的无标签融合策略在高度模糊场景下仍有优化空间。

In this paper, we introduced the Text-Guided Dual-Stream Learning (TDSL) framework, which tackles generalized multimodal face anti-spoofing by jointly exploiting class-token alignment and patch-token attention within the CLIP paradigm. Extensive experiments on four benchmark datasets under multiple evaluation protocols demonstrate that TDSL achieves state-of-the-art cross-domain generalization, substantially outperforming both unimodal and multimodal baselines. The key components include the Class Token Alignment (CTA) stream equipped with the U-shaped Text-Image Alignment (U-TIA) module, which reconciles adaptation depth with generalization preservation, and the Patch Attention Block (PAB), which precisely captures fine-grained spoofing artifacts under textual guidance. Despite these advances, several limitations remain. The framework relies on manually predefined textual descriptions, whose quality and coverage may constrain the upper bound of semantic alignment. Moreover, the label-free fusion strategy in PAB at inference time leaves room for improvement in highly ambiguous scenarios. Future work will focus on more flexible alignment architectures and more elaborate fine‑grained spoofing‑cue capture mechanisms, so as to sustain robust generalization under more extreme domain shifts.

\textbf{Acknowledgements.} This work was supported by the National Natural Science Foundation of China under Grant 62576216 and Guangdong Provincial Key Laboratory under Grant 2023B1212060076.
\bibliography{myref}
\end{document}